\documentclass[letterpaper,10pt,conference]{ieeeconf}
\IEEEoverridecommandlockouts                            
\makeatletter
\let\NAT@parse\undefined
\makeatother
\usepackage[colorlinks]{hyperref}
\hypersetup{colorlinks=true,linkcolor=red,citecolor=blue,urlcolor=magenta}

\usepackage[utf8]{inputenc}
\usepackage[T1]{fontenc}
\usepackage{amsmath,amssymb}
\usepackage{graphicx}
\usepackage{multirow}
\usepackage{makecell}
\usepackage{booktabs}
\usepackage[table,dvipsnames]{xcolor} 

\usepackage{verbatim}
\usepackage{pifont}
\usepackage[ruled,linesnumbered]{algorithm2e}

\begin{document}

\title{\LARGE\bf
OccluAfford: Structure-Aware Affordance Learning for Deformable Object Manipulation under Self-Occlusion
}

\author{Wanjun Jia$^{1}$, Kang Li$^{1}$, Chunting Wang$^{1}$, Fan Yang$^{2}$, Zijie Mai$^{1}$,\\Wenrui Chen$^{1,3}$, Hui Zhang$^{1,3}$, Kailun Yang$^{1,3,*}$, and Zhiyong Li$^{1,3,*}$
\thanks{This work was partially supported by the National Natural Science Foundation of China under Grant No. 62273137, No. 62473139, No. U23A20341, and No. 62388101, the Hunan Provincial Research and Development Project under Grant 2025QK3019, and the Hunan Science Fund for Distinguished Young Scholars under Grant 2024JJ2027.}
\thanks{$^{1}$W. Jia, K. Li, C. Wang, Z. Mai, W. Chen, H. Zhang, K. Yang, and Z. Li are with the School of Artificial Intelligence and Robotics, Hunan University, Changsha 410006, China.
(E-mail: kailun.yang@hnu.edu.cn, zhiyong.li@hnu.edu.cn.)}
\thanks{$^{2}$F. Yang is with the School of Artificial Intelligence, Changsha University of Science and Technology, Changsha 410118, China.}
\thanks{$^{3}$W. Chen, H. Zhang, K. Yang, and Z. Li are also with the National Engineering Research Center of Robot Visual Perception and Control Technology, Hunan University, Changsha 410082, China.}
\thanks{$^{*}$Corresponding authors: Kailun Yang and Zhiyong Li.}
}

\maketitle
\thispagestyle{empty}
\pagestyle{empty}

\begin{abstract}
Deformable objects exhibit high degrees of freedom, complex deformations, and frequent self-occlusion during multi-stage manipulation. For relatively large cloth objects, self-occlusion obscures potential grasp regions and their spatial relationships, challenging single-view affordance perception and evaluation. To address these challenges, we propose OccluAfford, a structure-aware affordance learning framework for two-stage grasp point localization and optimization under self-occlusion. First, we integrate randomized deformation generation, programmatic demonstrations, and task outcome feedback to automatically construct a multiview manipulation dataset without manual pointwise annotations. Second, we construct a global structural response field using sparse task-relevant 3D keypoints and their spatial relationships, and distill complementary cross-view structural information into single-view representations to enhance grasp affordance perception under self-occlusion. Furthermore, an action-conditioned candidate grasp optimization strategy leverages task outcomes and demonstration-guided geometric preferences to improve grasp point selection under complex deformations. Experiments on tablecloths and garments demonstrate that, under more severe self-occlusion during second grasping, OccluAfford reduces localization error by an average of $11.5\%$ and improves localization success rates by $8.71$ percentage points on average compared with the baseline. Real-world experiments on a Unitree G1-D robot further demonstrate the feasibility of our method. The project page is available at \url{https://occluafford.github.io}.

\end{abstract}

\section{Introduction}

Deformable object manipulation is an important research direction in robotics~\cite{wang2025goal}, with applications in garment organization~\cite{wu2025garmentpile}, flexible material handling~\cite{zhao2025learning}, and industrial assembly of flexible components~\cite{chen2025multi}. As typical deformable objects, cloth objects exhibit high degrees of freedom and complex deformations, and relatively large cloth objects often require multi-stage manipulation. During manipulation, grasping and lifting continuously alter cloth configurations, while gravity-induced deformation and self-occlusion lead to incomplete geometric observations, making task-relevant affordance perception and subsequent grasp point localization particularly challenging.

\begin{figure}[!t]
\centering
\includegraphics[width=\columnwidth]{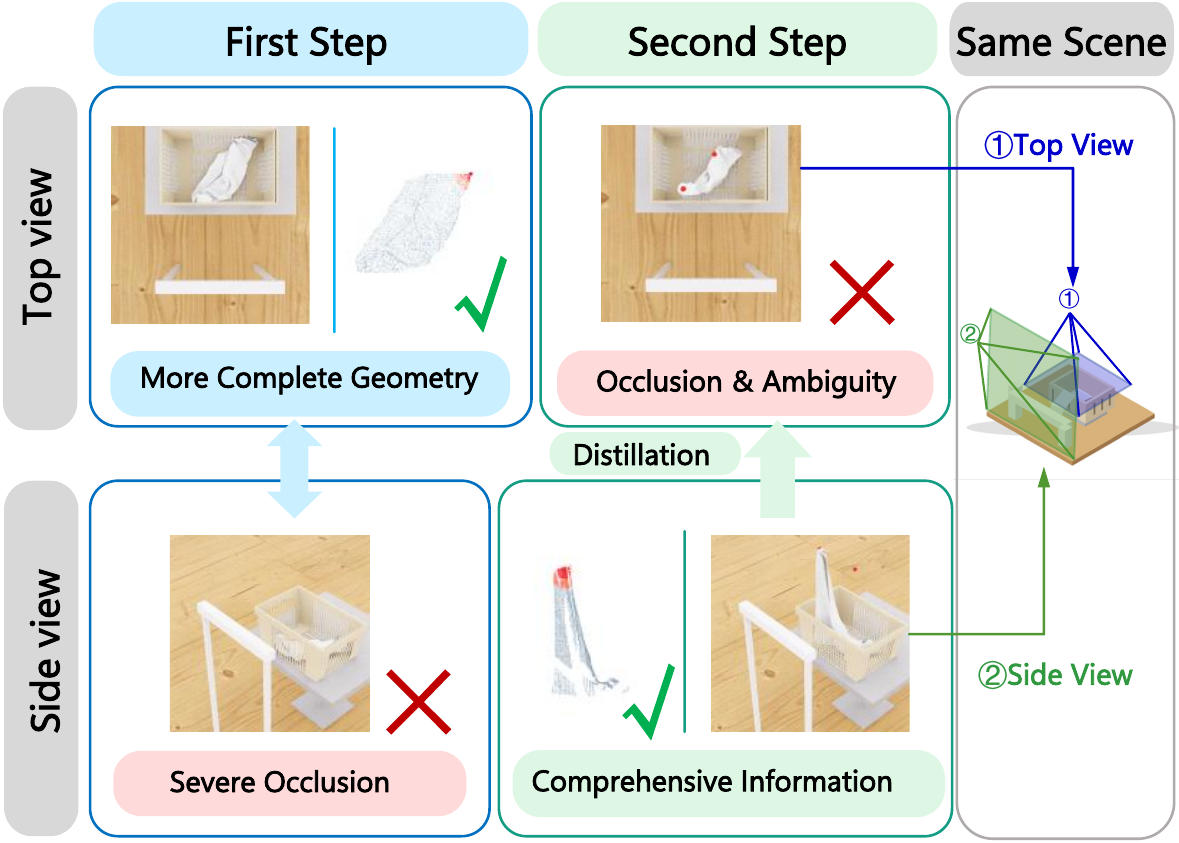}
\vskip-1ex
\caption{Cross-view complementarity in two-stage cloth manipulation. In the first step, the top view provides relatively complete geometric observations, while in the second step, the side view reveals complementary structural information occluded from above.}
\label{fig:observation_challenge}
\vskip-3ex
\end{figure}

For relatively large cloth objects, folds and overlapping layers obscure the spatial relationships between potential grasp regions, making simultaneous selection of two grasp points challenging. An initial grasp and lift can partially unfold the cloth, revealing additional geometric cues. However, the resulting deformation also changes geometric visibility across viewpoints, making complementary observations valuable for subsequent grasping~\cite{li2015regrasping}. As illustrated in Fig.~\ref{fig:observation_challenge}, in the first stage, the top view captures relatively complete cloth geometry and provides informative structural cues for initial grasp point localization, whereas the side view suffers from substantial occlusion. In the second stage, lifting causes the cloth to drape under gravity, resulting in severe self-occlusion and ambiguity in grasp point localization from the top view. Meanwhile, the side view reveals complementary structural information that is difficult to observe from above. Such stage-dependent differences in geometric visibility motivate cross-view structural learning to enhance grasp affordance perception under self-occlusion while maintaining single-view inference, simplifying real-world deployment.

Existing studies on deformable object manipulation have primarily explored manipulation data construction~\cite{de2026dataset,lu2024garmentlab}, geometric structure perception~\cite{chi2021garmentnets,longhini2024clothsplatting,hou2024key}, and affordance learning~\cite{wu2025afforddp,deng2025clasp,wu2025garmentpile}. Geometric perception methods seek to recover or represent object structures under complex deformations. For example, Key-Grid~\cite{hou2024key} constructs structured representations using sparse keypoints and their connectivity. Affordance learning bridges object perception and action selection by modeling the relationships among objects, actions, and their effects~\cite{montesano2008learning,korekata2026affordance}. GarmentPile~\cite{wu2025garmentpile} leverages point-level affordances and geometric relationships for grasp selection and scene adjustment in cluttered garment scenarios. However, complete geometric reconstruction and continuous multiview observations may introduce additional modeling and sensing costs. For two-stage cloth manipulation, learning grasp affordances from a single view under self-occlusion still poses three major challenges:
(1) difficulty in acquiring affordance supervision, as manual pointwise annotations cannot efficiently cover diverse deformation states and manipulation stages;
(2) incomplete structural information from single-view observations, as manipulation-induced deformation and self-occlusion obscure potential grasp regions and their spatial relationships; and
(3) insufficient assessment of grasp suitability, as direct coordinate regression does not explicitly compare alternative grasp locations based on task outcomes and demonstrations.

To address these challenges, we propose OccluAfford, a structure-aware affordance learning framework for two-stage grasp point localization and optimization of relatively large deformable objects under self-occlusion. First, we integrate randomized deformation generation, programmatic demonstrations, and task outcome feedback to automatically construct a manipulation dataset with multistage and multiview observations, 3D grasp point demonstrations, and outcome supervision without manual pointwise annotations.
Second, we construct a global structural response field using sparse task-relevant 3D keypoints and their spatial relationships. Through cross-view structural response distillation, complementary structural information from side-view observations is transferred to the top-view branch, enhancing grasp affordance perception and subsequent grasp point localization under self-occlusion.
Finally, we propose a coarse-to-fine action-conditioned candidate grasp optimization strategy that samples grasp locations around the initial prediction and assesses their suitability based on task outcomes and demonstration-guided geometric preferences. The final grasp point is selected by fusing their standardized scores.

Experimental results show that OccluAfford achieves first-stage outcome classification accuracies of $90.00\%$ and $82.05\%$ on tablecloth and garment manipulation tasks, respectively.
Compared with GarmentPile~\cite{wu2025garmentpile}, OccluAfford reduces the mean localization error of the second grasp point by an average of $11.5\%$ and improves the localization success rate by an average of $8.71$ percentage points across both object categories. Real-world experiments on a Unitree G1-D robot further demonstrate the feasibility of our framework.

Our contributions can be summarized as follows:
\begin{itemize}
    \item We propose OccluAfford, a structure-aware affordance learning framework for two-stage grasp localization and optimization under self-occlusion.
    \item We introduce cross-view structural response distillation using sparse task-relevant 3D keypoints and their spatial relationships to enhance single-view grasp affordance perception, and action-conditioned candidate optimization guided by task outcomes and demonstrations.
    \item We develop an automated data construction method using randomized deformations, programmatic demonstrations, and task outcome feedback to provide 3D grasp point annotations and outcome supervision without manual labeling, and validate our framework through simulation and real-world experiments.
\end{itemize}

\section{Related Work}

\subsection{Affordance Learning for Robotic Manipulation}
Affordance characterizes potential interactions with objects~\cite{gibson1977theory}, serving as a bridge between visual perception and decision-making in robotic manipulation.
Existing studies mainly incorporate affordances into manipulation policies in three ways~\cite{li2026passive}: 
(1) Explicit input, where keypoints~\cite{yuan2024robopoint}, interaction regions~\cite{liu2026affordance2action}, or affordance heatmaps~\cite{tang2025uad} are used as  policy inputs;
(2) Implicit representation, where affordance features are learned within the model to facilitate action generation, as exemplified by PALM~\cite{Liu_2026_CVPR} and AffordanceWAM~\cite{you2026affordancewam}; 
and (3) Optimization signals, where affordance-related rewards or candidate action evaluations are employed to guide policy optimization. RLAfford~\cite{geng2023rlafford} learns point-level affordances from interaction feedback and incorporates them into reward design.
Nakamoto~\textit{et al.} proposed V-GPS~\cite{nakamoto2024steering}, which employs a value function learned through offline reinforcement learning to rerank candidate actions generated by a pretrained policy, thereby improving action selection.
V-JEPA 2-AC~\cite{assran2025v} predicts future latent states conditioned on actions for robotic planning.
To improve grasp point selection, we propose an action-conditioned candidate grasp optimization strategy that integrates task outcome feedback and demonstration-guided geometric preferences into affordance scoring.

\begin{figure*}[!t]
\centering
\includegraphics[width=\textwidth]{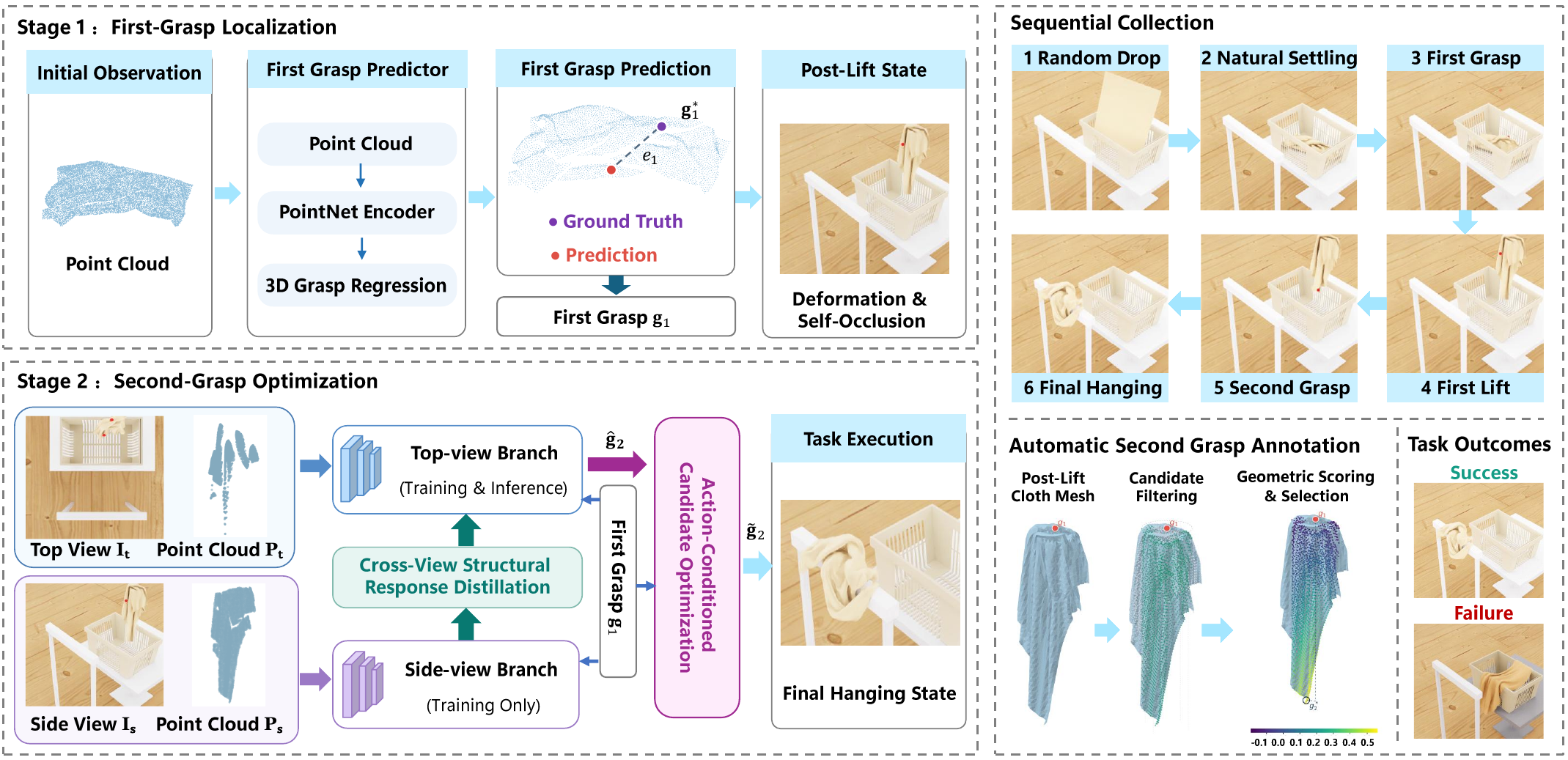}
\vskip-1ex
\caption{Overview of OccluAfford for deformable object manipulation under self-occlusion. Left: Two-stage grasp point localization and optimization with cross-view structural response distillation and action-conditioned candidate optimization. Right: Outcome-supervised data construction, including sequential collection, automatic grasp annotation, and task outcome feedback.
}
\label{fig:pipeline}
\vskip-3ex
\end{figure*}

\subsection{Deformable Object Perception and Representation}
Complex deformations and self-occlusion hinder complete geometric perception during deformable object manipulation.
Existing studies address this challenge through multiview perception, 3D reconstruction, and dynamic modeling. Flat'n'Fold~\cite{zhuang2025flat} provides synchronized multi-view RGB-D observations, point clouds, and manipulation demonstrations for garment perception and manipulation. GarmentNets~\cite{chi2021garmentnets} recovers complete garment geometry through canonical space shape completion, whereas UniClothDiff~\cite{tian2025uniclothdiff} employs diffusion models to reconstruct cloth states from partial observations.
Dynamic 3D Gaussian tracking~\cite{zhang2024dynamics} combines Gaussian representations with sparse control particles for deformation tracking and dynamics modeling. Despite these advances, complete reconstruction and dense state modeling may incur substantial computational costs, motivating compact structural representations for manipulation.

Sparse 3D keypoints and their spatial relationships provide an alternative for representing deformable geometry.
Skeleton merger~\cite{Shi_2021_CVPR} learns keypoints and their connectivity to construct 3D skeletal representations, while Key-Grid~\cite{hou2024key} models keypoint connections through spatial grid heatmaps.
For garment manipulation, CLASP~\cite{deng2025clasp} connects task planning with action execution through semantic keypoints. GarmentPile~\cite{wu2025garmentpile} incorporates garment geometry and inter-object relationships into point-level affordance learning for grasp selection, and GarmentPile++~\cite{li2026garmentpile++} extends this approach with vision-language reasoning and dual-arm collaboration.
However, transferring complementary structural information across viewpoints remains challenging.
Unlike methods focusing on geometric reconstruction, we propose cross-view structural response distillation using sparse task-relevant 3D keypoints and their spatial relationships to improve grasp localization from a single view under self-occlusion.

\section{Methodology}

Following the task formulation (Sec.~\ref{sec:problem_formulation}), OccluAfford comprises three components for two-stage grasp localization and optimization under self-occlusion (Fig.~\ref{fig:pipeline}, left). Automated data construction integrates randomized deformations, programmatic demonstrations, and task outcome feedback to provide grasp and outcome supervision without manual labeling (Fig.~\ref{fig:pipeline}, right; Sec.~\ref{sec:data_construction}). Cross-view structural response distillation transfers complementary structural cues from the side-view to the top-view branch using sparse task-relevant 3D keypoints and spatial relationships to mitigate self-occlusion (Sec.~\ref{sec:cross_view_learning}).
Action-conditioned candidate optimization refines grasp predictions through Gaussian sampling and fusion of task outcome and demonstration-guided geometric preference scores (Sec.~\ref{sec:candidate_optimization}).

\subsection{Task Formulation and Manipulation Procedure}
\label{sec:problem_formulation}

We consider a two-stage grasping and hanging task for relatively large cloth objects. Given a cloth object randomly piled in a storage basket, the robot performs initial grasping, lifting, second grasping, and hanging. Grasping and lifting induce deformation and self-occlusion, obscuring potential grasp regions and complicating subsequent grasp localization. The task is divided into initial grasp localization and subsequent grasp localization and optimization.

In the first stage, we predict the first grasp position and task success probability from the top-view point cloud $P_0^t$ as
\begin{equation}
(\hat{\mathbf{g}}_1,\hat{y}_1)=f_{\theta_1}(P_0^t),
\quad
\hat{\mathbf{g}}_1\in\mathbb{R}^3,\ \hat{y}_1\in[0,1].
\label{eq:first_grasp}
\end{equation}
where $f_{\theta_1}$ denotes the first grasp prediction network, and $\hat y_1$ estimates the overall task success probability for auxiliary outcome prediction. The executed first grasp position is denoted by $\mathbf g_1$.

In the second stage, after the initial grasp and lift, the robot obtains a top-view observation $O_t=(I_t,P_t)$ of the deformed cloth, where $I_t$ and $P_t$ denote the RGB image and 3D point cloud, respectively. Given $\mathbf g_1$, the second grasp point is initially predicted as
\begin{equation}
\hat{\mathbf{g}}_2=f_{\theta_2}(I_t,P_t,\mathbf{g}_1),
\qquad
\hat{\mathbf{g}}_2\in\mathbb{R}^3.
\label{eq:second_grasp}
\end{equation}
where $f_{\theta_2}$ denotes the second grasp localization network.

To mitigate structural information loss under self-occlusion, paired side-view observations $O_s=(I_s,P_s)$ guide cross-view structural response distillation during training.
Action-conditioned candidate optimization refines the initial prediction into the final grasp point $\tilde{\mathbf{g}}_2$.
At inference, the second stage requires only $O_t$ and $\mathbf{g}_1$.

\subsection{Outcome-Supervised Data Construction}
\label{sec:data_construction}
To reduce reliance on manual pointwise affordance annotations, we develop an automated data construction method using cloth hanging as a multistage task, as illustrated in Fig.~\ref{fig:pipeline} (right). We integrate randomized deformations, programmatic grasping demonstrations, and task outcome feedback to obtain multiview observations, 3D grasp point demonstrations, and episode-level outcome labels.

\textbf{Randomized Deformation State Generation.}
We establish a cloth-hanging environment in Isaac Sim with a storage basket and hanging device, where a particle-based cloth model simulates nonrigid deformations and contact interactions. In each episode, we randomize the cloth's shape, size, appearance, and initial pose. The cloth is randomly dropped into the basket and settles naturally under gravity and contact constraints (Fig.~\ref{fig:pipeline}, right, Sequential Collection, Steps~1-2), generating diverse initial configurations with folds, overlaps, and self-occlusion.

\textbf{Programmatic Grasping Demonstration Generation.}
Following natural settling, sequential collection proceeds with initial grasping, lifting, second grasping, and final hanging (Fig.~\ref{fig:pipeline}, right, Steps~3-6). First, we randomly sample the initial grasp position $\mathbf g_1$ from the top-view point cloud and lift the cloth using a simulated attachment constraint, generating diverse draped configurations. Second, as illustrated in Fig.~\ref{fig:pipeline} (right, Automatic Second Grasp Annotation), we use the complete post-lift cloth mesh available in simulation to automatically determine the second grasp point. Candidate surface points are filtered according to their relative heights, horizontal distances, and spatial constraints with respect to $\mathbf g_1$. The remaining candidates are evaluated based on vertical draping distances and horizontal offsets to select $\mathbf g_2^*$. The cloth is then transferred to the hanging device using dual-point attachment constraints and released.
Multiview RGB images, 3D point clouds, and camera parameters are recorded before the first grasp and after lifting, together with grasp positions and relative displacement, providing geometric supervision for grasp localization and optimization.

\textbf{Task Outcome Feedback and Automatic Annotation.}
After releasing the cloth, we evaluate its final geometric state to determine task success. An episode is labeled successful only if it is valid and satisfies all three geometric criteria:
\begin{equation}
\begin{aligned}
y = \mathbb{I}\big[
v \land \bar{z} \geq h_c
\land \rho_{\mathrm{bar}} \geq \eta_b
\land \rho_{\mathrm{ground}} \geq \eta_g
\big],
\end{aligned}
\label{eq:outcome_label}
\end{equation}
where $v$ indicates whether manipulation is completed normally and the observations are valid, $\bar{z}$ denotes the cloth particle centroid height, and $\rho_{\mathrm{bar}}$ and $\rho_{\mathrm{ground}}$ represent the proportions of particles reaching the hanging height threshold and remaining above the ground clearance threshold, respectively. The parameters $h_c$, $\eta_b$, and $\eta_g$ denote the corresponding decision thresholds. The resulting episode labels supervise task outcome prediction in the first stage and candidate evaluation in the second stage.

Following this procedure, we collected $200$ valid episodes for tablecloth hanging, including $131$ episodes with rectangular cloths and $69$ with circular cloths. Rectangular cloths range from $63.85$ to $73.72$~cm in length and $43.02$ to $50.28$~cm in width, while circular cloths have diameters of $59.98$-$71.95$~cm. Of these episodes, $180$ were labeled as successful and $20$ as failed. Using a fixed random seed, we split the dataset into $160$ training and $40$ validation episodes.

\subsection{Cross-View Structural Response Distillation}
\label{sec:cross_view_learning}
\begin{figure}[!t]
    \centering
    \includegraphics[width=\columnwidth]{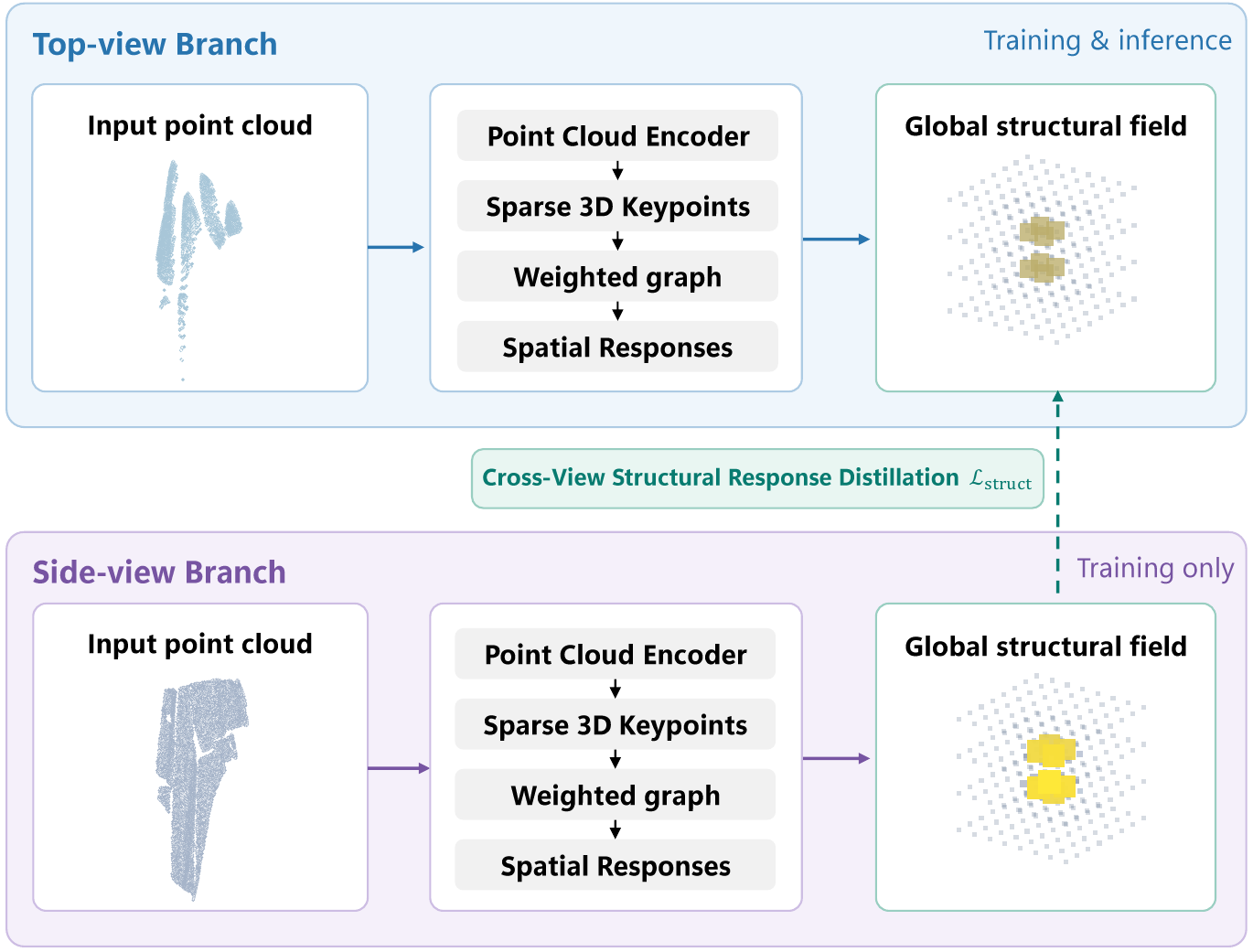}
    \vskip-1ex
     \caption{Illustration of cross-view structural response distillation. Complementary structural information is transferred from the side-view to the top-view branch during training.}
    \label{fig:cross_view}
    \vskip-3ex
\end{figure}

After lifting, cloth deformation and self-occlusion obscure geometric cues, complicating second grasp localization. Although side-view observations provide complementary information, multiview inference increases sensing demands. We propose cross-view structural response distillation using sparse task-relevant 3D keypoints and their spatial relationships. As illustrated in Fig.~\ref{fig:cross_view}, the side-view branch guides the top-view branch during training, enhancing grasp affordance perception while maintaining single-view inference.

\textbf{Feature Encoding for Grasp Regression and Structural Learning.}
We construct top-view and side-view branches with identical architectures but independent parameters, receiving post-lift observations $(I_t,P_t)$ and $(I_s,P_s)$, respectively. Point clouds are independently centered and scale-normalized. Within each branch $v\in\{t,s\}$, grasp regression and structural learning share a point cloud encoder extracting pointwise geometric features $\mathbf U_v$ and global features $\mathbf z_v$, while an RGB encoder extracts image features $\mathbf r_v$.

The regression head $H_{\mathrm{loc},v}$ fuses $\mathbf z_v$, $\mathbf r_v$, and the executed first grasp position $\mathbf g_1$ to predict the second grasp position $\hat{\mathbf g}_{2,v}$ and its displacement $\hat{\boldsymbol\delta}_v$ relative to $\mathbf g_1$:
\begin{equation}
[\hat{\mathbf g}_{2,v};\hat{\boldsymbol\delta}_v]
=H_{\mathrm{loc},v}
([\mathbf z_v;\mathbf r_v;\mathbf g_1]).
\end{equation}

\textbf{Task-Relevant Keypoints and Global Structural Response Field.}
Following Key-Grid~\cite{hou2024key}, we model sparse task-relevant 3D keypoints and their spatial relationships to provide a compact structural representation of deformed cloth for cross-view distillation.

The keypoint prediction head $H_{\mathrm{kp},v}$ maps $\mathbf U_v$ to $M$ response maps over $N$ input points. The $j$-th structural keypoint $\mathbf q_j^{(v)}\in\mathbb R^3$ is obtained by weighted aggregation:
\begin{equation}
\mathbf q_j^{(v)}
=\sum_{n=1}^{N}
\pi_{jn}^{(v)}\hat{\mathbf p}_n^{(v)},
\quad j=1,\ldots,M,
\end{equation}
where $\pi_{jn}^{(v)}=\operatorname{Softmax}_n
(H_{\mathrm{kp},v}(\mathbf U_v)_{jn})$
denotes the normalized contribution of input point $n$ to keypoint $j$, and $\hat{\mathbf p}_n^{(v)}$ denotes the normalized 3D coordinate of point $n$.

To model spatial relationships, the $M$ keypoints are connected into a weighted graph with $M(M-1)/2$ edges in $\mathcal E$. The edge prediction head $H_{\mathrm{edge},v}$ adaptively predicts connection weights $\alpha_{ij}^{(v)}=\sigma(H_{\mathrm{edge},v}(\mathbf z_v)_{ij})$ for varying cloth configurations, where $\sigma$ denotes the sigmoid function.

Since self-occlusion can make cross-view keypoint correspondence unreliable, we rasterize weighted graphs onto regular 3D grids of identical resolution in their respective normalized spaces, avoiding explicit keypoint matching. Given $G$ query positions $\{\mathbf x_m\}_{m=1}^{G}$, the spatial response of edge $(i,j)$ at $\mathbf x_m$ is
\begin{equation}
\psi_{m,ij}^{(v)}
=\alpha_{ij}^{(v)}
\exp\left(
-\frac{
d^2\left(\mathbf x_m,
\overline{\mathbf q_i^{(v)}\mathbf q_j^{(v)}}\right)
}{\tau_g}
\right),
\end{equation}
where $d(\cdot)$ measures the shortest Euclidean distance from $\mathbf x_m$ to the segment connecting keypoints $i$ and $j$, and $\tau_g>0$ controls spatial decay. The global structural response field aggregates connection responses:
\begin{equation}
F_v(\mathbf x_m)
=\max_{(i,j)\in\mathcal E}\psi_{m,ij}^{(v)},
\quad F_v\in\mathbb R^G.
\end{equation}

\textbf{Structural Response Distillation and Localization Learning.}
During training, both branches are supervised using the demonstrated second grasp point $\mathbf g_2^*$ and relative displacement $\Delta\mathbf g^*=\mathbf g_2^*-\mathbf g_1$. The localization loss for each branch is formulated using the Smooth L1 loss $\ell_{\mathrm{loc}}$:
\begin{equation}
\mathcal L_v=
\ell_{\mathrm{loc}}(\hat{\mathbf g}_{2,v},\mathbf g_2^*)
+\ell_{\mathrm{loc}}(\hat{\boldsymbol\delta}_v,
\Delta\mathbf g^*).
\end{equation}

To compensate for structural information obscured in the top view, the side-view field serves as the distillation target:
\begin{equation}
\mathcal L_{\mathrm{struct}}
=\operatorname{MSE}(F_t,\operatorname{sg}(F_s)),
\end{equation}
where $\operatorname{sg}(\cdot)$ stops gradients through the side-view field. Structural distillation guides feature learning for grasp localization via the shared top-view encoder.

The objective combines localization and distillation losses:
\begin{equation}
\mathcal L_{\mathrm{total}}
=\mathcal L_t+\mathcal L_s+
\lambda_{\mathrm{struct}}\mathcal L_{\mathrm{struct}},
\end{equation}
where $\lambda_{\mathrm{struct}}$ controls the distillation strength.

\subsection{Action-Conditioned Candidate Optimization}
\label{sec:candidate_optimization}
\begin{figure}[!t]
    \centering
    \includegraphics[width=\columnwidth]{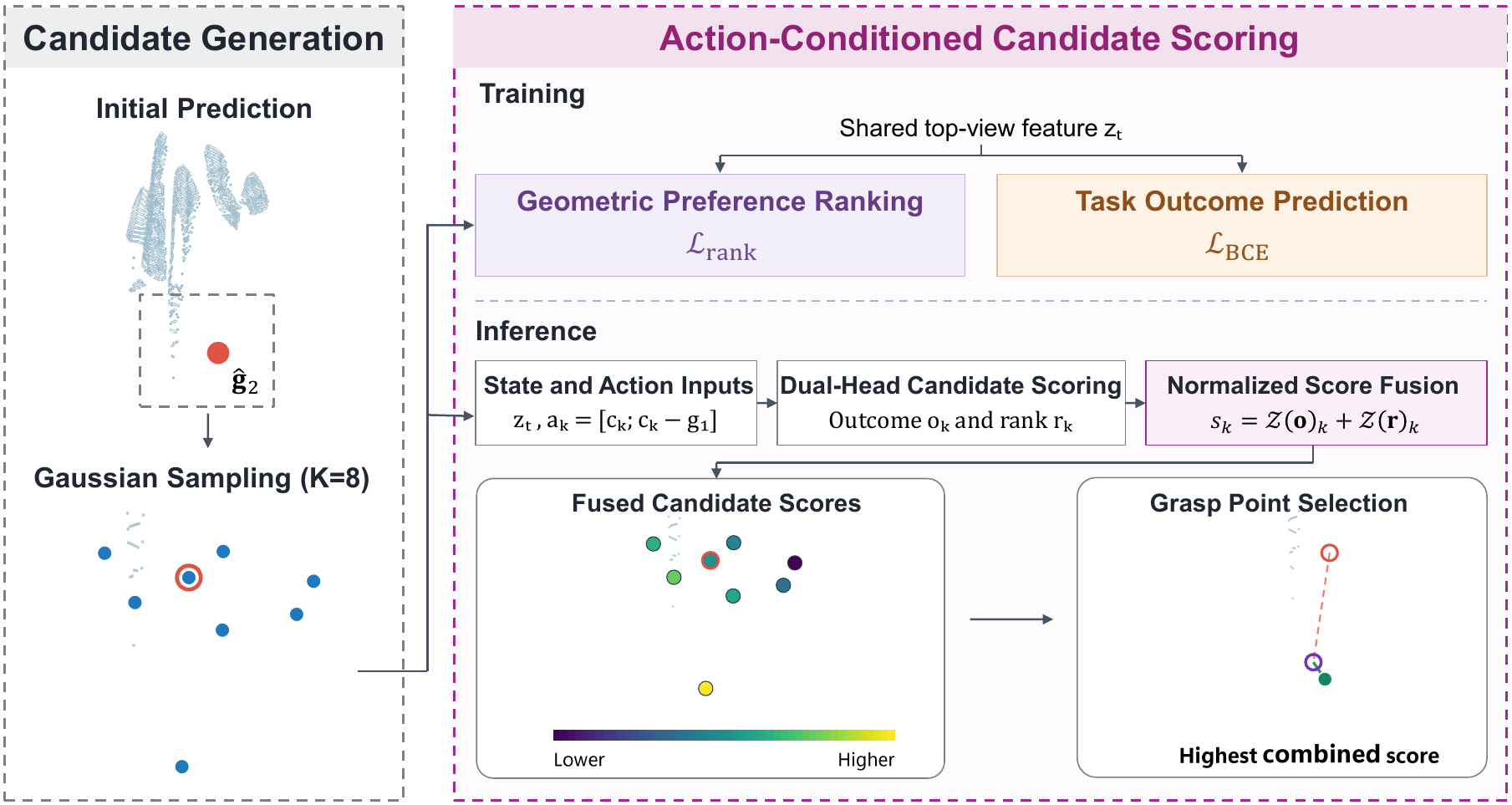}
    \vskip-1ex
    \caption{Action-conditioned candidate optimization for second grasp localization. Eight candidates are evaluated through task outcome prediction and demonstration-guided geometric preference ranking. The candidate with the highest combined score after standardization is selected.
    \textcolor{red}{$\bullet$} Initial prediction,
    \textcolor{blue}{$\bullet$} sampled candidates,
    \textcolor{green!60!black}{$\bullet$} selected candidate, and
    \textcolor{violet}{$\bullet$} ground truth.
    }
    \label{fig:action_refinement}
    \vskip-3ex
\end{figure}

Although cross-view structural response distillation improves grasp localization under self-occlusion, single-point supervision does not explicitly assess the suitability of neighboring grasp locations. 
We therefore generate candidates around the initial prediction and introduce action-conditioned candidate optimization guided by task outcomes and demonstration-based geometric preferences. 
As illustrated in Fig.~\ref{fig:action_refinement}, the method comprises Gaussian candidate generation, dual-head scoring, and grasp point selection through normalized score fusion.

\textbf{Gaussian Candidate Generation.}
After localization training, we freeze the visual branches and retain the top-view prediction $\mathbf c_0=\hat{\mathbf g}_2=\hat{\mathbf g}_{2,t}$ as the sampling center. We generate $K-1$ neighboring candidates as $\mathbf c_k=\mathbf c_0+\sigma_c\boldsymbol\epsilon_k$, where $\boldsymbol\epsilon_k\sim\mathcal N(\mathbf 0,\mathbf I_3)$, $k=1,\ldots,K-1$, and $\sigma_c$ controls the sampling spread. The candidate set is denoted by $\mathcal C=\{\mathbf c_k\}_{k=0}^{K-1}$.

To capture the spatial relationship between grasps, each candidate is encoded by its absolute position and displacement relative to the executed first grasp:
\begin{equation}
\mathbf a_k=[\mathbf c_k;\mathbf c_k-\mathbf g_1]\in\mathbb R^6.
\end{equation}

\textbf{Action-Conditioned Candidate Evaluation.}
For two-stage cloth manipulation, second grasp suitability depends on the current cloth configuration and the first grasp position. We employ two complementary heads using the top-view global geometric feature $\mathbf z_t$ and action representations. The outcome head estimates task success for each candidate action, while the ranking head captures fine-grained geometric preferences among neighboring candidates.

Task outcome prediction models the relationship between cloth states, grasp actions, and manipulation outcomes. Given the recorded action $\mathbf a_{\mathrm{exec}}=[\mathbf g_2^{\mathrm{exec}};\mathbf g_2^{\mathrm{exec}}-\mathbf g_1]$, the task success logit is predicted as $\ell_{\mathrm{succ}}=H_{\mathrm{succ}}(\mathbf z_t,E_a(\mathbf a_{\mathrm{exec}}))$, where $E_a$ and $H_{\mathrm{succ}}$ denote the action encoder and outcome prediction head, respectively. Using the episode-level outcome label $y\in\{0,1\}$, we minimize a weighted binary cross-entropy loss $\mathcal L_{\mathrm{BCE}}$, where $w_{\mathrm{pos}}$ weights positive samples to address class imbalance.

Due to cloth folding and overlapping, neighboring grasp locations may differ in manipulation suitability. We introduce a coordinate-aware ranker to capture subtle spatial differences and favor candidates closer to successful demonstrations. A state encoder $f_{\mathrm{state}}$ maps $\mathbf z_t$ into a state embedding, while $f_a$ encodes normalized and raw action coordinates:
\begin{equation}
\begin{aligned}
\mathbf h_{\mathrm{state}}&=
f_{\mathrm{state}}(\mathrm{LN}(\mathbf z_t)),\\
\mathbf h_{a,k}&=
f_a(\mathrm{LN}(\mathbf a_k))+f_a(\mathbf a_k).
\end{aligned}
\end{equation}
Layer normalization (LN) stabilizes feature scales, while raw coordinates preserve absolute spatial differences. The ranking head $H_{\mathrm{rank}}$ fuses these embeddings and their elementwise interaction:
\begin{equation}
s_k^{\mathrm{rank}}=
H_{\mathrm{rank}}(
[\mathbf h_{\mathrm{state}};\mathbf h_{a,k};
\mathbf h_{\mathrm{state}}\odot\mathbf h_{a,k}]),
\end{equation}
where $\odot$ denotes elementwise multiplication.

To learn geometric preferences, we construct a soft target distribution from candidate distances to the demonstrated second grasp point $\mathbf g_2^*$:
\begin{equation}
p_k^*=
\frac{\exp(-\|\mathbf c_k-\mathbf g_2^*\|_2/\tau_r)}
{\sum_{j=0}^{K-1}\exp(-\|\mathbf c_j-\mathbf g_2^*\|_2/\tau_r)},
\end{equation}
where $\tau_r>0$ controls distribution sharpness. The predicted distribution $p_k=\operatorname{Softmax}(\mathbf s^{\mathrm{rank}})_k$ yields the ranking loss $\mathcal L_{\mathrm{rank}}=-\sum_{k=0}^{K-1}p_k^*\log p_k$. This loss is computed only for successful episodes to avoid unreliable preferences from failed demonstrations.

\textbf{Candidate Optimization and Grasp Point Selection.}
The two heads are jointly optimized via
\begin{equation}
\mathcal L_{\mathrm{opt}}=
\mathcal L_{\mathrm{BCE}}+
\lambda_r\mathcal L_{\mathrm{rank}},
\label{eq:optimization_loss}
\end{equation}
where $\lambda_r$ weights the ranking loss.

During inference, both heads produce outcome logits $o_k=H_{\mathrm{succ}}(\mathbf z_t,E_a(\mathbf a_k))$ and preference scores $r_k=s_k^{\mathrm{rank}}$.
We independently standardize both scores across the $K$ candidates in each frame and fuse them with equal weights:
\begin{equation}
s_k=
\mathcal Z(\mathbf o)_k+
\mathcal Z(\mathbf r)_k,
\label{eq:score_fusion}
\end{equation}
where $\mathcal Z$ denotes zero-mean, unit-variance standardization, with near-constant scores suppressed.

The candidate with the highest combined score is selected:
\begin{equation}
\tilde{\mathbf g}_2=\mathbf c_{k^*},
\qquad
k^*=\arg\max_{0\leq k<K}s_k.
\label{eq:final_grasp_selection}
\end{equation}

\section{Experiments}
\label{sec:experiments}

\subsection{Experimental Setup}
\label{sec:exp_setup}

\textbf{Datasets and Implementation Details.}
We evaluate OccluAfford on tablecloths and garments using datasets constructed through the same automated procedure. All models are trained and evaluated on one NVIDIA GeForce RTX 3090 GPU. Point clouds are sampled to 4096 points, and RGB images are resized to $128\times128$. PointNet++~\cite{qipointnetpp2017} is the default point cloud encoder. Cross-view structural response distillation uses $M=20$ keypoints and a $16\times16\times8$ query grid. The localization network is frozen during action-conditioned candidate optimization with $K=8$ candidates.

\begin{table}[!t]
\centering
\caption{Comparison of two-stage grasp localization on different deformable objects.}
\vskip-1ex
\label{tab:two_stage_results}
\scriptsize
\renewcommand{\arraystretch}{1.1}
\setlength{\tabcolsep}{3pt}
\begin{tabular*}{\columnwidth}{@{\extracolsep{\fill}}llcccc@{}}
\toprule
\multirow{2}{*}{Object} & \multirow{2}{*}{Method}
& \multicolumn{2}{c}{First Grasp}
& \multicolumn{2}{c}{Second Grasp} \\
\cmidrule(lr){3-4}\cmidrule(lr){5-6}
& & \shortstack{MeanDist\\(cm) $\downarrow$}
& \shortstack{Cls. Acc.\\(\%) $\uparrow$}
& \shortstack{MeanDist\\(cm) $\downarrow$}
& \shortstack{SR@0.10\\(\%) $\uparrow$} \\
\midrule
\multirow{2}{*}{Garment}
& \mbox{GarmentPile~\cite{wu2025garmentpile}}
& \textbf{14.28} & \textbf{82.05} & 11.83 & 50.00 \\
& Ours
& 15.61 & \textbf{82.05} & \textbf{11.13} & \textbf{53.13} \\
\midrule
\multirow{2}{*}{Tablecloth}
& \mbox{GarmentPile~\cite{wu2025garmentpile}}
& \textbf{13.27} & 87.50 & 12.76 & 45.71 \\
& Ours
& 14.13 & \textbf{90.00} & \textbf{10.59} & \textbf{60.00} \\
\bottomrule
\end{tabular*}
\vskip-3ex
\end{table}

\textbf{Evaluation Metrics.}
Let $d_i=\|\mathbf g_i^{\mathrm{pred}}-\mathbf g_i^*\|_2$ denote the Euclidean distance between predicted and demonstrated grasp positions.
For both stages, we report the mean localization error (MeanDist) as $\frac{100}{N_l}\sum_{i=1}^{N_l}d_i$ ($cm$). First-stage outcome classification accuracy (Cls.~Acc.) is computed as $\frac{100}{N_c}\sum_{i=1}^{N_c}\mathbb I(\hat y_i=y_i)$, where $\hat y_i$ and $y_i$ denote predicted and reference binary labels, respectively.
Second-stage localization success (SR@0.10) is defined as $\frac{100}{N_l}\sum_{i=1}^{N_l}\mathbb I(d_i<0.10)$.
Here, $N_l$ and $N_c$ denote the numbers of localization and classification samples, respectively. SR@0.10 measures geometric localization accuracy within $10cm$, independently of physical task success.

\subsection{Two-Stage Grasp Localization Performance}
\label{sec:main_results}

We compare OccluAfford with GarmentPile~\cite{wu2025garmentpile} on tablecloths and garments, using an additional garment dataset constructed through the same collection procedure. As shown in Table~\ref{tab:two_stage_results}, although first grasp localization errors increase slightly for both categories, first-stage outcome classification accuracy improves on tablecloths and remains unchanged on garments. In contrast, OccluAfford consistently improves second grasp localization, reducing MeanDist by an average of $11.5\%$ and increasing SR@0.10 by an average of $8.71$ percentage points. These consistent gains across both categories demonstrate the effectiveness of our framework under complex deformations and self-occlusion.

\begin{figure}[!t]
\centering
\includegraphics[width=0.9\columnwidth]{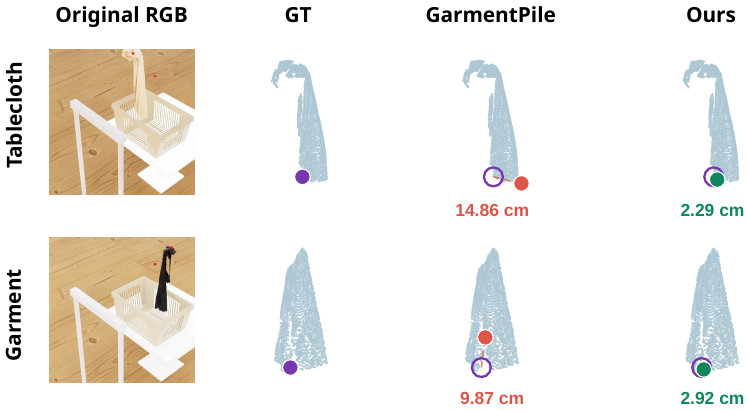}
\vskip-1ex
\caption{Qualitative comparison of second-grasp localization.
The \textcolor{violet}{$\bullet$} purple, \textcolor{red}{$\bullet$} red, and \textcolor{green!60!black}{$\bullet$} green markers denote the ground truth, GarmentPile prediction, and our prediction, respectively.
Localization errors are shown below.}
\label{fig:second_grasp_vis}
\vskip-1ex
\end{figure}

\begin{table}[!t]
\centering
\caption{Component ablation results on second-grasp localization for tablecloth manipulation.}
\vskip-1ex
\label{tab:component_ablation}
\begin{tabular}{cccc}
\toprule
\makecell{Cross-View\\Structural Distillation} &
\makecell{Candidate\\Optimization} &
\makecell{MeanDist (cm)$\downarrow$} &
\makecell{SR@0.10 (\%)$\uparrow$} \\
\midrule
 & & 12.76 & 45.71 \\
\checkmark & & 11.69 & 57.14 \\
\checkmark & \checkmark & \textbf{10.59} & \textbf{60.00} \\
\bottomrule
\end{tabular}
\vskip-2ex
\end{table}

\textbf{Qualitative Visualization.}
Fig.~\ref{fig:second_grasp_vis} presents representative second-grasp localization results on tablecloths and garments. Compared with GarmentPile, our method produces predictions closer to the ground truth under deformation and self-occlusion, reducing localization errors from $14.86cm$ to $2.29cm$ for the tablecloth example and from $9.87cm$ to $2.92cm$ for the garment example.

\subsection{Ablation Studies}
\label{sec:structure_ablation}

\textbf{Effectiveness of the Proposed Components.}
We progressively incorporate cross-view structural response distillation and action-conditioned candidate optimization into the baseline. As shown in Table~\ref{tab:component_ablation}, structural distillation reduces MeanDist from $12.76$~cm to $11.69$~cm and improves SR@0.10 from $45.71\%$ to $57.14\%$. Candidate optimization further reduces MeanDist to $10.59$~cm and increases SR@0.10 to $60.00\%$, highlighting the complementary benefits of structural perception and local grasp refinement.

\textbf{Effect of Structural Representation.}
We compare global Grid and Sphere representations with and without local responses. As shown in Table~\ref{tab:structure_ablation}, both global representations outperform the baseline. Although Sphere achieves a slightly lower MeanDist ($11.67$ \textit{vs.} $11.69$~cm), Grid yields a higher SR@0.10 ($57.14\%$ \textit{vs.} $54.29\%$).
Adding local responses degrades performance, suggesting that local geometric cues may be less reliable under deformation and self-occlusion. We therefore adopt the global Grid representation.

\begin{table}[!t]
\centering
\caption{Structural representation ablation on tablecloths.}
\vskip-1ex
\label{tab:structure_ablation}
\resizebox{\linewidth}{!}{
\begin{tabular}{cccc}
\toprule
Global & Local & MeanDist (cm) & SR@0.10 (\%) \\
Representation & Representation & $\downarrow$ & $\uparrow$ \\
\midrule
-- & -- & 12.76 & 45.71 \\
Grid & -- & 11.69 & \textbf{57.14} \\
Grid & Grid & 13.74 & 40.00 \\
Grid & Sphere & 14.04 & 42.86 \\
Sphere & -- & \textbf{11.67} & 54.29 \\
Sphere & Sphere & 12.12 & 45.71 \\
\bottomrule
\end{tabular}
}
\vskip-1ex
\end{table}

\textbf{Effect of Candidate Scoring Strategies.}
\label{sec:candidate_ablation}
We compare task outcome prediction, geometric preference ranking, and their normalized score fusion. As shown in Table~\ref{tab:candidate_ablation}, outcome prediction alone degrades localization performance, suggesting that episode-level supervision may insufficiently distinguish neighboring candidates. Preference ranking slightly reduces MeanDist without improving SR@0.10. Combining both scores achieves the lowest MeanDist ($10.59$~cm) and highest SR@0.10 ($60.00\%$), highlighting the complementary benefits of task outcomes and fine-grained geometric preferences.

\begin{table}[!t]
\centering
\caption{Ablation of candidate scoring strategies on the tablecloth validation set.}
\vskip-1ex
\label{tab:candidate_ablation}
\resizebox{\linewidth}{!}{
\begin{tabular}{lcccc}
\toprule
Method & Outcome & Preference & MeanDist (cm) & SR@0.10 (\%) \\
& Prediction & Ranking & $\downarrow$ & $\uparrow$ \\
\midrule
Initial Prediction & & & 11.69 & 57.14 \\
Outcome-only & \checkmark & & 12.28 & 54.29 \\
Rank-only & & \checkmark & 11.51 & 57.14 \\
Outcome+Rank & \checkmark & \checkmark & \textbf{10.59} & \textbf{60.00} \\
\bottomrule
\end{tabular}
}
\vskip-1ex
\end{table}

\textbf{Sensitivity to Candidate Set Size.}
\label{sec:candidate_number}
We evaluate $K\in\{4,8,16,32\}$.
As shown in Table~\ref{tab:candidate_number}, increasing $K$ from 4 to 8 reduces MeanDist from $11.40$~cm to $10.59$~cm and improves SR@0.10 from $45.71\%$ to $60.00\%$. Increasing $K$ from 8 to 32 further reduces MeanDist by only $0.08$~cm without improving SR@0.10. We therefore adopt $K=8$.

\begin{table}[!t]
\centering
\caption{Effect of candidate set size on tablecloths. Both metrics are reported at the epoch with the lowest MeanDist.}
\vskip-1ex
\label{tab:candidate_number}
\begin{tabular}{ccc}
\toprule
Number of Candidates $K$ & MeanDist (cm) $\downarrow$ & SR@0.10 (\%) $\uparrow$ \\
\midrule
4 & 11.40 & 45.71 \\
8 & 10.59 & \textbf{60.00} \\
16 & 10.54 & \textbf{60.00} \\
32 & \textbf{10.51} & \textbf{60.00} \\
\bottomrule
\end{tabular}
\vskip-2ex
\end{table}

\subsection{Compatibility with Point Cloud Backbones}
\label{sec:backbone_compatibility}
To assess architectural generality, we integrate OccluAfford with PointNet++~\cite{qipointnetpp2017}, PointHC~\cite{shaopointhc2025}, PointNeXt~\cite{qian2022pointnext}, LitePT~\cite{yuelitept2026}, and dense adaptations of Point Transformer V3~\cite{wu2024ptv3}, Sonata~\cite{wu2025sonata}, and Concerto~\cite{zhang2025concerto}. Each localization network is trained from scratch for $100$ epochs and frozen for another $100$ epochs of candidate optimization. As shown in Table~\ref{tab:backbone_compatibility}, OccluAfford accommodates diverse point cloud backbones. PointNet++ and PointHC achieve comparable performance, both reaching an SR@0.10 of $60.00\%$. We adopt PointNet++ as the default encoder.

\begin{table}[!t]
\centering
\caption{Performance across point cloud backbones under a separate training protocol.}
\vskip-1ex
\label{tab:backbone_compatibility}
\begin{tabular}{lcc}
\toprule
Backbone & MeanDist (cm) $\downarrow$ & SR@0.10 (\%) $\uparrow$ \\
\midrule
PointNet++~\cite{qipointnetpp2017} & \textbf{10.59} & \textbf{60.00} \\
PointHC~\cite{shaopointhc2025} & 10.60 & \textbf{60.00} \\
PointNeXt~\cite{qian2022pointnext} & 10.70 & 54.30 \\
LitePT~\cite{yuelitept2026} & 11.00 & 54.30 \\
Point Transformer V3$^\dagger$~\cite{wu2024ptv3} & 11.60 & 57.10 \\
Sonata$^\dagger$~\cite{wu2025sonata} & 11.70 & 51.40 \\
Concerto$^\dagger$~\cite{zhang2025concerto} & 12.20 & 45.70 \\
\bottomrule
\multicolumn{3}{l}{\footnotesize $^\dagger$ Dense adaptations trained from scratch.} \\
\end{tabular}
\vskip-2ex
\end{table}

\begin{figure}[!t]
    \centering
    \includegraphics[width=\columnwidth]{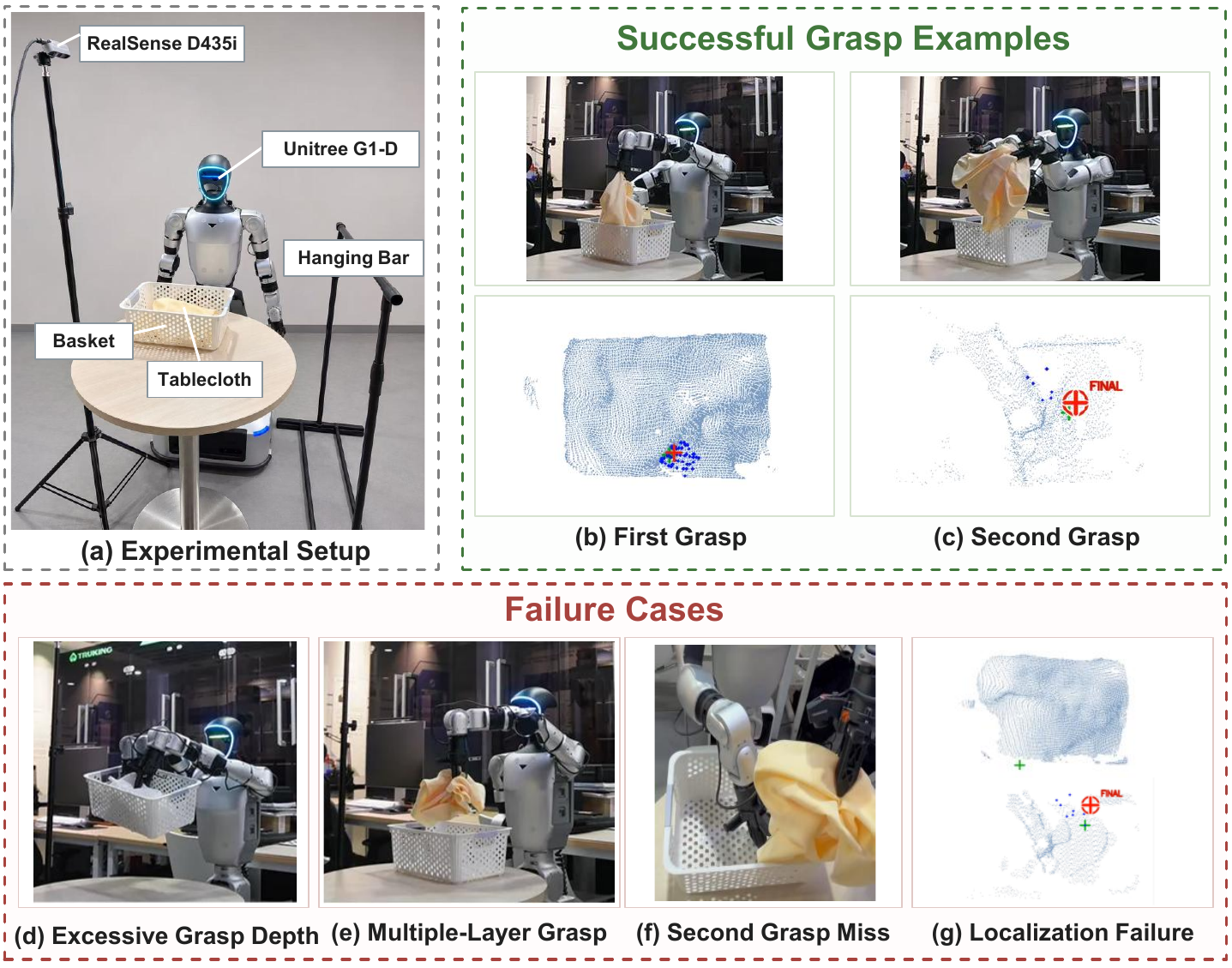}
    \vskip-1ex
    \caption{Real-robot experiments on a Unitree G1-D robot.
    (a) Experimental setup. 
    (b)-(c) Successful grasps and corresponding predictions. (d)-(g) Representative failure cases.}
    \label{fig:real_world_cases}
    \vskip-3ex
\end{figure}

\subsection{Real-Robot Experiments}
\label{sec:real_robot}

\textbf{Experimental Setup.}
To evaluate the practical applicability of OccluAfford under real-world deformation and self-occlusion, we conduct experiments using a Unitree G1-D robot and an Intel RealSense D435i RGB-D camera. As shown in Fig.~\ref{fig:real_world_cases}(a), the experimental platform includes a storage basket, a hanging bar, and a fixed overhead camera. The camera is connected to a PC for RGB-D data acquisition and model inference, while the robot receives manipulation commands via Wi-Fi.
Following the simulation procedure, the robot first localizes and grasps the cloth from the initial top-view point cloud. After lifting, updated RGB-D observations and the executed first grasp position are used for second grasp localization and candidate optimization. Both stages rely exclusively on top-view observations without additional side-view sensing.

\textbf{Experimental Results.}
Across $20$ real-world trials, the first grasp succeeds in $8$ trials ($40\%$), while both grasp stages succeed in $2$ trials ($10\%$). Fig.~\ref{fig:real_world_cases} (b)-(c) shows successful grasping examples and corresponding grasp point predictions.
Unlike simulated point clouds, real-world point clouds contain background interference even after restricting the observation region, which may distort perceived cloth geometry and reduce grasp localization accuracy. Typical failures include excessive grasp depth causing interference with the basket bottom (d), grasping multiple cloth layers that complicate second grasp localization (e), and localization errors causing the second grasp to miss the cloth (f). Multilayer grasping may increase self-occlusion after lifting, obscuring potential grasp regions. Inaccurate grasp predictions are further illustrated in (g).
These results demonstrate the preliminary feasibility of two-stage grasping from a single view while highlighting challenges in geometric perception and grasp execution during transfer from simulation to reality.

\section{Conclusion and Future Work}

We propose OccluAfford, a structure-aware affordance learning framework for two-stage grasp localization and optimization under self-occlusion. Automated data construction integrates randomized deformations, programmatic demonstrations, and task outcome feedback to provide affordance supervision without manual pointwise annotations. By modeling sparse task-relevant 3D keypoints and their spatial relationships, cross-view structural response distillation transfers complementary structural information from the side-view to the top-view branch, enhancing grasp affordance perception while maintaining single-view inference. Action-conditioned candidate optimization combines task outcome prediction and demonstration-guided geometric preference ranking to improve second grasp selection under complex deformations. Simulations demonstrate OccluAfford's effectiveness, while robot trials suggest preliminary feasibility for two-stage cloth manipulation. However, discrepancies in geometric perception and grasp execution remain challenges for sim-to-real transfer. Future work will address these discrepancies and extend the framework to diverse deformable objects and manipulation tasks.

\bibliographystyle{IEEEtran}   
\bibliography{ref} 

\begin{thebibliography}{10}
\providecommand{\url}[1]{#1}
\csname url@samestyle\endcsname
\providecommand{\newblock}{\relax}
\providecommand{\bibinfo}[2]{#2}
\providecommand{\BIBentrySTDinterwordspacing}{\spaceskip=0pt\relax}
\providecommand{\BIBentryALTinterwordstretchfactor}{4}
\providecommand{\BIBentryALTinterwordspacing}{\spaceskip=\fontdimen2\font plus
\BIBentryALTinterwordstretchfactor\fontdimen3\font minus \fontdimen4\font\relax}
\providecommand{\BIBforeignlanguage}[2]{{%
\expandafter\ifx\csname l@#1\endcsname\relax
\typeout{** WARNING: IEEEtran.bst: No hyphenation pattern has been}%
\typeout{** loaded for the language `#1'. Using the pattern for}%
\typeout{** the default language instead.}%
\else
\language=\csname l@#1\endcsname
\fi
#2}}
\providecommand{\BIBdecl}{\relax}
\BIBdecl

\bibitem{wang2025goal}
S.~Wang, M.~Leonetti, and M.~Dogar, ``Goal-conditioned model simplification for {1-D} and {2-D} deformable object manipulation,'' \emph{IEEE Transactions on Robotics}, vol.~41, pp. 4023--4040, 2025.

\bibitem{wu2025garmentpile}
R.~Wu, Z.~Zhu, Y.~Wang, Y.~Chen, J.~Wang, and H.~Dong, ``{GarmentPile:} {Point-level} visual affordance guided retrieval and adaptation for cluttered garments manipulation,'' in \emph{Proc. CVPR}, 2025, pp. 6950--6959.

\bibitem{zhao2025learning}
C.~Zhao, C.~Jiang, L.~Luo, S.~Yuan, Q.~Chen, and H.~Yu, ``Learning thin deformable object manipulation with a multisensory integrated soft hand,'' \emph{IEEE Transactions on Robotics}, vol.~41, pp. 4606--4621, 2025.

\bibitem{chen2025multi}
K.~Chen \emph{et~al.}, ``Multi-robot assembly of deformable linear objects using multi-modal perception,'' in \emph{Proc. IROS}, 2025, pp. 20\,303--20\,310.

\bibitem{li2015regrasping}
Y.~Li \emph{et~al.}, ``Regrasping and unfolding of garments using predictive thin shell modeling,'' in \emph{Proc. ICRA}.\hskip 1em plus 0.5em minus 0.4em\relax IEEE, 2015, pp. 1382--1388.

\bibitem{de2026dataset}
V.-L. De~Gusseme \emph{et~al.}, ``A dataset and benchmark for robotic cloth unfolding grasp selection: The {ICRA} 2024 cloth competition,'' \emph{The International Journal of Robotics Research}, p. 02783649251414885, 2026.

\bibitem{lu2024garmentlab}
H.~Lu \emph{et~al.}, ``{GarmentLab:} {A} unified simulation and benchmark for garment manipulation,'' in \emph{Proc. NeurIPS}, 2024, pp. 11\,866--11\,903.

\bibitem{chi2021garmentnets}
C.~Chi and S.~Song, ``{GarmentNets:} {Category-level} pose estimation for garments via canonical space shape completion,'' in \emph{Proc. ICCV}, 2021, pp. 3304--3313.

\bibitem{longhini2024clothsplatting}
A.~Longhini \emph{et~al.}, ``{Cloth-Splatting:} {3D} state estimation from {RGB} supervision for deformable objects,'' in \emph{Proc. CoRL}, 2024, pp. 2845--2865.

\bibitem{hou2024key}
C.~Hou, Z.~Xue, B.~Zhou, J.~Ke, L.~Shao, and H.~Xu, ``{Key-Grid:} {Unsupervised} {3D} keypoints detection using grid heatmap features,'' in \emph{Proc. NeurIPS}, 2024, pp. 49\,154--49\,179.

\bibitem{wu2025afforddp}
S.~Wu \emph{et~al.}, ``{AffordDP:} {Generalizable} diffusion policy with transferable affordance,'' in \emph{Proc. CVPR}, 2025, pp. 6971--6980.

\bibitem{deng2025clasp}
Y.~Deng, C.~Tang, C.~Yu, L.~Li, and D.~Hsu, ``{CLASP:} {General-purpose} clothes manipulation with semantic keypoints,'' \emph{The International Journal of Robotics Research}, p. 02783649261478649, 2025.

\bibitem{montesano2008learning}
L.~Montesano, M.~Lopes, A.~Bernardino, and J.~Santos-Victor, ``Learning object affordances: From sensory--motor coordination to imitation,'' \emph{IEEE Transactions on Robotics}, vol.~24, no.~1, pp. 15--26, 2008.

\bibitem{korekata2026affordance}
R.~Korekata, Q.~Xie, Y.~Bisk, and K.~Sugiura, ``Affordance {RAG}: Hierarchical multimodal retrieval with affordance-aware embodied memory for mobile manipulation,'' \emph{IEEE Robotics and Automation Letters}, vol.~11, no.~3, pp. 2706--2713, 2026.

\bibitem{gibson1977theory}
J.~J. Gibson, ``The theory of affordances,'' in \emph{Perceiving, Acting, and Knowing: Toward an Ecological Psychology}, R.~Shaw and J.~Bransford, Eds.\hskip 1em plus 0.5em minus 0.4em\relax Hillsdale, NJ: Lawrence Erlbaum Associates, 1977, pp. 67--82.

\bibitem{li2026passive}
G.~Li \emph{et~al.}, ``From passive perception to active interaction: {A} survey of affordance learning for embodied {AI},'' \emph{Preprints}, 2026.

\bibitem{yuan2024robopoint}
W.~Yuan \emph{et~al.}, ``{RoboPoint:} {A} vision-language model for spatial affordance prediction for robotics,'' \emph{arXiv preprint arXiv:2406.10721}, 2024.

\bibitem{liu2026affordance2action}
L.~Liu \emph{et~al.}, ``{Affordance2Action:} {Task-conditioned} scene-level affordance grounding for real-time manipulation,'' \emph{arXiv preprint arXiv:2606.04172}, 2026.

\bibitem{tang2025uad}
Y.~Tang \emph{et~al.}, ``{UAD:} {Unsupervised} affordance distillation for generalization in robotic manipulation,'' in \emph{Proc. ICRA}, 2025, pp. 3822--3831.

\bibitem{Liu_2026_CVPR}
Y.~Liu \emph{et~al.}, ``{PALM:} {Progress-aware} policy learning via affordance reasoning for long-horizon robotic manipulation,'' in \emph{Proc. CVPR}, 2026, pp. 28\,096--28\,110.

\bibitem{you2026affordancewam}
J.~You \emph{et~al.}, ``{AffordanceWAM:} {Affordance-aware} joint world-action modeling for robot manipulation,'' \emph{arXiv preprint arXiv:2609.22332}, 2026.

\bibitem{geng2023rlafford}
Y.~Geng, B.~An, H.~Geng, Y.~Chen, Y.~Yang, and H.~Dong, ``{RLAfford:} {End-to-end} affordance learning for robotic manipulation,'' in \emph{Proc. ICRA}, 2023, pp. 5880--5886.

\bibitem{nakamoto2024steering}
M.~Nakamoto, O.~Mees, A.~Kumar, and S.~Levine, ``Steering your generalists: Improving robotic foundation models via value guidance,'' in \emph{Proc. CoRL}, 2024, pp. 4996--5013.

\bibitem{assran2025v}
M.~Assran \emph{et~al.}, ``{V-JEPA 2:} {Self-supervised} video models enable understanding, prediction and planning,'' \emph{arXiv preprint arXiv:2506.09985}, 2025.

\bibitem{zhuang2025flat}
L.~Zhuang, S.~Fan, Y.~Ru, F.~P. Audonnet, P.~Henderson, and G.~Aragon-Camarasa, ``{Flat'n'Fold:} {A} diverse multi-modal dataset for garment perception and manipulation,'' in \emph{Proc. ICRA}, 2025, pp. 7937--7944.

\bibitem{tian2025uniclothdiff}
T.~Tian, H.~Li, B.~Ai, X.~Yuan, Z.~Huang, and H.~Su, ``Diffusion dynamics models with generative state estimation for cloth manipulation,'' in \emph{Proc. CoRL}, 2025, pp. 1703--1725.

\bibitem{zhang2024dynamics}
M.~Zhang, K.~Zhang, and Y.~Li, ``Dynamic {3D} gaussian tracking for graph-based neural dynamics modeling,'' in \emph{Proc. CoRL}, 2024, pp. 1851--1862.

\bibitem{Shi_2021_CVPR}
R.~Shi, Z.~Xue, Y.~You, and C.~Lu, ``Skeleton merger: An unsupervised aligned keypoint detector,'' in \emph{Proc. CVPR}, 2021, pp. 43--52.

\bibitem{li2026garmentpile++}
M.~Li \emph{et~al.}, ``{GarmentPile++:} {Affordance-driven} cluttered garments retrieval with vision-language reasoning,'' in \emph{Proc. ICRA}, 2026, pp. 18\,711--18\,718.

\bibitem{qipointnetpp2017}
C.~R. Qi, L.~Yi, H.~Su, and L.~J. Guibas, ``{PointNet++:} {Deep} hierarchical feature learning on point sets in a metric space,'' in \emph{Proc. NeurIPS}, 2017, pp. 5099--5108.

\bibitem{shaopointhc2025}
Y.~Shao, G.~Tong, and H.~Peng, ``{Exploring High-Contrast Areas Context for {3D} Point Cloud Segmentation via {MLP-driven} Discrepancy Mechanism},'' \emph{Computers \& Graphics}, vol. 129, p. 104222, 2025.

\bibitem{qian2022pointnext}
G.~Qian \emph{et~al.}, ``{PointNeXt:} {Revisiting} {PointNet++} with improved training and scaling strategies,'' in \emph{Proc. NeurIPS}, vol.~35, 2022, pp. 23\,192--23\,204.

\bibitem{yuelitept2026}
Y.~Yue \emph{et~al.}, ``{LitePT:} {Lighter} yet stronger point transformer,'' in \emph{Proc. CVPR}, 2026, pp. 24\,173--24\,184.

\bibitem{wu2024ptv3}
X.~Wu \emph{et~al.}, ``Point transformer {V3:} {Simpler}, faster, stronger,'' in \emph{Proc. CVPR}, 2024, pp. 4840--4851.

\bibitem{wu2025sonata}
------, ``Sonata: Self-supervised learning of reliable point representations,'' in \emph{Proc. CVPR}, 2025, pp. 22\,193--22\,204.

\bibitem{zhang2025concerto}
Y.~Zhang \emph{et~al.}, ``Concerto: Joint {2D-3D} self-supervised learning emerges spatial representations,'' in \emph{Proc. NeurIPS}, 2025, pp. 69\,498--69\,522.

\end{thebibliography}
\end{document}